\documentclass[11pt,a4paper]{article}
\usepackage[margin=0.88in]{geometry}
\usepackage[T1]{fontenc}
\usepackage{lmodern}
\usepackage{amsmath,amssymb,amsfonts}
\usepackage{graphicx}
\usepackage{booktabs}
\usepackage{array}
\usepackage{xcolor}
\usepackage{microtype}
\usepackage[font=small,labelfont=bf]{caption}
\usepackage[numbers,sort&compress]{natbib}
\usepackage{hyperref}

\hypersetup{
  colorlinks=true,
  linkcolor=blue!60!black,
  citecolor=blue!60!black,
  urlcolor=blue!60!black,
  pdftitle={StreamDNA: Zero-Retrain Scaling, Activity-Normalized Plasticity, and Event-Driven Metabolic Digital Phylogeny from a 1-KB Two-Cell Genome},
  pdfauthor={Yaonan Qu}
}

\title{\textbf{StreamDNA: Zero-Retrain Scaling,\\Activity-Normalized Plasticity, and\\Event-Driven Metabolic Digital Phylogeny from a\\1-KB Two-Cell Genome}}
\author{Yaonan Qu \\
\texttt{EdwardOptimization@gmail.com} \\
\footnotesize Code, Frozen Genomes \& FP64 Audit Receipts: \url{https://github.com/EdwardOptimization/streamdna}}
\date{December 2026}

\begin{document}
\maketitle

\begin{abstract}
Can an evolved local learning rule transfer to larger networks and unfamiliar bodies without retraining? We study five generations of StreamDNA using three evolutionary seeds per arm. Widening a frozen 2,560-byte rule from 64 to 2,048 units per hidden layer raises vision accuracy from 74.5\% to 100.0\% and distractor memory from 58.3\% to 93.1\%. Dual eligibility traces support 15-step one-shot attribution even after removing a motor gate and a consolidation multiplier ($62.5\pm23.3\%$, mean $\pm$ sample SD). We then evolve a vertex and an edge rule across six simulated 2D environments. With activity-normalized currents and updates and one dendritic scalar, adding hidden neurons still reduces mean final-stage fitness under extensive metabolic costs (v9.3). With pool-normalized event costs and revised sensors (v9.4), expanding from 48 to 64 slots and from zero to eight initially active hidden neurons improves fitness by 8.17 points on a paired 64-world prefix (1.22 without the messenger). A local CPU replay yields 5.72 points. The contrast is sensitive to numerical environment and does not isolate the effect of energy pricing. In MuJoCo, all six champions retain a ball throughout 768 hand episodes, matching a static cradle. After disabling one leg's actuators, two champions benefit from continued plasticity. All six quadruped mean scores fall below static standing. Deep-crevice extraction and cooperative shell fracture remain unsolved.
\end{abstract}

\section{Introduction}
Empirical scaling laws~\cite{kaplan2020scaling,hoffmann2022training} relate predictive loss to training budgets. A different scaling question arises from the genomic bottleneck~\cite{zador2019critique}. If evolution specifies a compact developmental program, how does behavior change when we allocate more neurons to a fixed program at deployment? This separates inherited rules from the connections acquired during a lifetime~\cite{soltoggio2018born}. We use ``zero-retrain'' to mean that inherited parameters stay fixed. Within-life plasticity remains enabled unless explicitly ablated.

Following Sutton's \emph{Bitter Lesson}~\cite{sutton2019bitter}, we ask how much control can be delegated to shared local rules. Three challenges are controlling the magnitude of updates when firing sparsity changes, conveying somatic information to synapses and pricing activity across different pool sizes. The byte counts below cover the inherited vector, including any padding. The interpreter, initialization, receptor processing, body, scoring and evolutionary search are additional design choices. In particular, a small genome does not imply a small working memory or low execution cost.

In this paper, we trace a falsification-driven progression across five sealed generations of \textbf{\texttt{StreamDNA}} (\texttt{v7.1} $\to$ \texttt{v8.0} $\to$ \texttt{v9.1} $\to$ \texttt{v9.3} $\to$ \texttt{v9.4}), addressing five empirical questions:
\begin{enumerate}
  \item \textbf{Zero-Retrain Deployment Scaling (\texttt{v7.1})}: Can a frozen $2{,}560\text{ B}$ local plasticity rule evolved only on $48\text{D}$ streams obey predictive saturating power laws across $32\times$ runtime layer widening ($D = 64 \to 2{,}048$) while delivering real hardware sparsity speedups and zero-shot 3D MuJoCo transfer?
  \item \textbf{Delayed Credit and Two-Cell Sufficiency (\texttt{v8.0})}: When hand-written $(1-m)$ metaplastic multipliers and separate motor gates $G_\omega$ are ablated, can two homogeneous primitives (\texttt{Pure-2-Cell}: vertex $C_\theta$ + directed edge $L_\phi$) solve leak-free $D=15$ delayed causal attribution?
  \item \textbf{Index-Symmetric Six-Stage Physical Phylogeny (\texttt{v9.0 $\to$ v9.1})}: Stripping away all neuron/layer indices, coactivity products, and psychological proxy rewards, can a $1{,}040\text{ B}$ \texttt{Pure-2-Cell} graph evolve across six energy-accounted 2D physical biomes (\texttt{S1..S6}), expand genome capacity ($1 \to 8\text{ KB}$) via zero-shock neutral duplication, and transfer zero-shot to 3D MuJoCo bodies?
  \item \textbf{Activity-$\mu$P and Unlabeled Dendritic Messaging (\texttt{v9.3})}: When blind-ballistic toxin exploits are closed, does combining Complete Activity-$\mu$P normalization $(E_{\text{pre}} + 1)^{-1/2}$ with a single-scalar unlabeled somatic-to-synapse dendritic messenger $\delta_i$ amplify lifetime synaptic learning ($\Delta L_\phi$) and unlock post-birth neurogenesis in a paired dual-arm (\texttt{dendrite} vs.\ \texttt{no\_dendrite}) phylogeny?
  \item \textbf{Event-Driven Cortical Energetics and Hidden-Interneuron Scaling (\texttt{v9.4})}: Does changing sensors and replacing \texttt{v9.3}'s extensive per-cell head tax with Attwell-Laughlin intensive event-driven synaptic ATP~\cite{attwell2001energy} coincide with positive zero-retrain hidden-interneuron scaling (\texttt{n48h0} $\to$ \texttt{n64h8} $\to$ \texttt{n256h8}) on Stage 6 while preserving zero-shot 3D MuJoCo adaptation?
\end{enumerate}

\paragraph{Methodological Discipline, Hierarchical Statistics, and Negative-Result Parity.}
We retain seeds 101, 202 and 303 and report their means and sample standard deviations ($n=3$, divisor $n-1$). The smallest two-sided exact signed-rank $p$ for three nonzero untied pairs is 0.25. Selected examples are identified by checkpoint. Stages within a lineage and repeated tests of the same seeds do not add independent lineages. Our comparisons are exploratory. The 3D tests use two-sided paired Wilcoxon signed ranks on episode score differences within each champion (128 common episode seeds, nominal $p$, no multiplicity adjustment, $p=1$ for numerically zero vectors). They test symmetry about zero, not a population mean or a retention rate. Blind refers to evaluation worlds held out from search, with reuse across versions. CPU evaluations use FP64 arithmetic with float32 genomes. Allocation counts refer to intercepted C++ allocations in instrumented loops and exclude setup, Python and simulator internals.

\section{Related Work}
\paragraph{Evolved Plasticity and Symmetry-Preserving Local Rules.}
Work on local learning rules includes evolutionary and gradient-based Hebbian systems~\cite{schmidhuber1987evolutionary,bengio1991learning,soltoggio2018born}, topology-augmenting neuroevolution (\emph{NEAT}~\cite{stanley2002evolving}), connection-cost modularity~\cite{clune2013evolutionary}, and differentiable plasticity with learned neuromodulation (\emph{Backpropamine}~\cite{miconi2018differentiable,miconi2019backpropamine}). Najarro and Risi~\cite{najarro2020meta} evolve synapse-specific Hebbian rules for randomly initialized weights. Their full rule assigns four ABCD coefficients and a learning rate to each synapse, giving $5M$ parameters for $M$ connections (quadratic in neuron count for dense connectivity). Variable Shared Meta-Learning (\emph{VSML}~\cite{kirsch2021meta}) shares recurrent update networks across a structured computation graph. Confavreux et al.~\cite{confavreux2025balancing} use evolution strategies in recurrent spiking networks and find that distinct plasticity rules can yield similar memory performance. In our later stages, derivative-free search evaluates shared vertex and edge rules in simulated physical environments with energy budgets. At fixed rule widths, the inherited parameter count stays constant as the runtime pool grows or dormant neurons activate. Synaptic storage still scales with connection count. We test transfer to MuJoCo~\cite{todorov2012mujoco} without optimizing the genome there. We make no head-to-head performance claim against these methods.

\paragraph{Three-Factor Eligibility Traces, Predictive Residuals, and Test-Time Adaptation.}
Bridging millisecond neural activity and behavioral-timescale reinforcement in biological circuits can involve local synaptic eligibility traces gated by delayed neuromodulatory third factors~\cite{fremaux2016neuromodulated,gerstner2018eligibility,bellec2020solution}, coupled with multi-timescale metaplasticity to mitigate catastrophic overwrite~\cite{fusi2005cascade,kirkpatrick2017overcoming} and sustain continual plasticity~\cite{dohare2024loss}. Cortical sensory learning has been modeled using local comparisons between external drive and recurrent predictions~\cite{rao1999predictive}. Whereas modern test-time-training sequence architectures (\emph{TTT}~\cite{sun2024learning}, \emph{Gated DeltaNet}~\cite{yang2024gated}) embed analytical inner-loop gradient steps inside backprop-trained backbones, \texttt{StreamDNA v9.3--v9.4} hardcodes neither eligibility decay equations, $(1-m)$ consolidation factors, pre$\times$post products, nor $x_i^{\text{ext}} - I_i$ prediction errors: two unlabeled edge states $(S_1, S_2)$ and a single unlabeled somatic-to-synapse scalar $\delta_i = \tanh(o_6)$ allow evolved dynamics. Their functional interpretation requires separate tests.

\paragraph{Width-Invariant Parametrization, Cortical Energy Budgets, and Gene Duplication.}
Maximal Update Parametrization ($\mu$P~\cite{yang2021feature,yang2022tuning}) shows that keeping feature updates $O(1)$ across network widths enables zero-shot width transfer in gradient-trained networks. Our term Activity-$\mu$P denotes a heuristic inspired by this goal. We do not derive an infinite-width limit. Building on embodied artificial evolution~\cite{sims1994evolving}, we model the costs of signaling separately from maintenance. Attwell and Laughlin~\cite{attwell2001energy} motivate event costs. Pool normalization is our modeling choice. Following work on gene duplication~\cite{ohno1970evolution} and function-preserving network expansion~\cite{chen2016net2net}, we also vary the capacity of the rule itself.

\section{\texorpdfstring{Architecture: From Three-Cell Stack to Activity-$\mu$P Two-Cell Graph}{Architecture: From Three-Cell Stack to Activity-muP Two-Cell Graph}}

\subsection{\texorpdfstring{Generations \texttt{v7.1} ($2{,}560\text{ B}$) and \texttt{v8.0} ($4{,}096\text{ B}$)}{Generations v7.1 (2,560 B) and v8.0 (4,096 B)}}
\texttt{StreamDNA v7.1} (\texttt{core/streamdna\_v7.hpp}, $640\times\text{float32} = 2{,}560\text{ B}$) parameterizes an arbitrary-depth asymmetric predictive stack ($W_{\text{bu}} \neq W_{\text{td}}^\top$, zero Layer-0 feedback loopback, contiguous 16-neuron blocks for hardware zero-skipping) using three shared SiLU micro-circuits (630 parameters and ten padding floats): a local neuron and block-threshold cell $C_\theta$ ($8 \to 24 \to 5$), a local synaptic and $(1-m)$-metaplastic cell $L_\phi$ ($8 \to 20 \to 3$), and a continuous motor/output gate $G_\omega$ ($6 \to 14 \to 1$).

The value readout in v7.1 lacks a dedicated multi-tick eligibility trace. \texttt{StreamDNA v8.0} (\texttt{core/streamdna\_v8.hpp}, $1{,}024\times\text{float32} = 4{,}096\text{ B}$) introduces local dual-timescale synaptic eligibility traces $(E_f, E_s)$ with DNA-learned decay rates and zero episodic buffers, alongside a compile-time \textbf{\texttt{Pure-2-Cell} scaffold ablation} (\texttt{-DSD8\_PURE\_2CELL=1}) that removes both $(1-m)$ consolidation and $G_\omega$.

\subsection{\texorpdfstring{\texttt{StreamDNA v9.1}--\texttt{v9.4}: Index-Symmetric \texttt{Pure-2-Cell} Graph}{StreamDNA v9.1-v9.4: Index-Symmetric Pure-2-Cell Graph}}
\texttt{StreamDNA v9} (\texttt{core/streamdna\_v9.hpp} through \texttt{core/streamdna\_v94.hpp}; Figure~\ref{fig:v91_v93}a) eliminates every remaining layer boundary, coordinate tag ($c_{\text{depth}}, c_{\text{time}}$), layer-wide $S_{\max}$ competition, hardcoded trace equation, and external \texttt{learn=false} mode switch. An organism's nervous system is a directed graph over a flat pre-allocated pool of $N_{\max}$ nodes ($N_{\max} \bmod 16 = 0$, allocated before stepping). The first $N_{\text{bnd}}$ nodes are boundary wires (sensory and motor, always awake), while the remaining $N_{\max} - N_{\text{bnd}}$ internal slots start either awake ($N_{\text{init,hid}}$) or dormant ($\text{alive}_i = 0 \Rightarrow u_i = h_i = 0$, $W_{\cdot i} = W_{i\cdot} = 0$, skipping cell evaluation and direct activity costs).

\paragraph{1. Per-Wire Receptor AGC and Mandatory All-Wire Birth Permutation.}
Each raw physical sensor wire $z_k(t)$ passes through an independent per-channel exponential automatic gain control (AGC) filter ($\mu_k(0)=0, v_k(0)=1$, zero cross-wire statistics):
\begin{equation}
  \mu_k(t) = (1 - \alpha_{\text{dc}})\mu_k(t-1) + \alpha_{\text{dc}} z_k(t), \qquad
  v_k(t) = (1 - \alpha_{\text{var}})v_k(t-1) + \alpha_{\text{var}}\big(z_k(t) - \mu_k(t)\big)^2,
  \label{eq:agc}
\end{equation}
producing $\tilde{z}_k(t) = \tanh\big((z_k(t) - \mu_k(t)) / \sqrt{v_k(t) + 0.04}\big)$. In \texttt{v9.0--v9.3}, $(\alpha_{\text{dc}}, \alpha_{\text{var}}) = (0.05, 0.05)$; in \texttt{v9.4}, $\alpha_{\text{dc}}$ is slowed to $0.002$ ($500$-tick receptor drift timescale, $\alpha_{\text{var}} = 0.02$) to slow adaptation to sustained input. At birth, a seeded permutation $\Pi \in S_{N_{\text{bnd}}}$ shuffles \emph{all} sensory and motor boundary wires ($N_{\text{bnd}} = 40$ in 2D physics and \texttt{Quad8-3D}; $N_{\text{bnd}} = 48$ in \texttt{Hand16-3D}). Equivariance means relabeling node states, edges and SplitMix64 random keys together. It does not imply identical trajectories after reassigning sensor ports alone. The FP64 permutation fixture allows absolute error up to $10^{-12}$.

\paragraph{2. Complete Activity-Normalized $\mu$P (\texttt{v9.3--v9.4}).}
Write $\mathcal{N}(a,b)$ for the deterministic standard-normal draw keyed by two integers and $N_{\rm init}=N_{\rm bnd}+N_{\rm init,hid}$. In \texttt{v9.0--v9.1}, off-diagonal awake birth weights were scaled by static initial graph size, $W_{ij}(0) = \frac{0.25}{\sqrt{N_{\text{init}}}}\mathcal{N}(\text{uid}_i,\text{uid}_j)$, with unnormalized currents $I_i = \sum_{j \in \mathcal{A}_t} W_{ij} h_{j,t-1}$ and unscaled updates $\Delta W_{ij}$. For fixed sparse activity, this birth scaling can attenuate internal currents. \texttt{StreamDNA v9.3--v9.4} initializes active birth weights at $O(1)$ scale, $W_{ij}(0) = 0.35\,\mathcal{N}(\text{uid}_i,\text{uid}_j)$ ($i,j<N_{\text{init}},\,i\ne j$), and normalizes both recurrent synaptic integration and weight updates by instantaneous presynaptic activity energy $E_{\text{pre}}(t) = \sum_{j=0}^{N_{\max}-1} h_j(t-1)^2$:
\begin{equation}
  \alpha_{\mu\text{P}}(t) = \frac{1}{\sqrt{E_{\text{pre}}(t) + 1}}, \qquad
  I_i(t) = \alpha_{\mu\text{P}}(t) \sum_{j \in \mathcal{A}_t} W_{ij}(t)\,h_j(t-1),
  \label{eq:mup_cur}
\end{equation}
where $\mathcal{A}_t = \{i \in [0, N_{\max}) : \text{alive}_i = 1\}$ is the compact pre-mitosis active node list. Because zero terms $h_j(t-1) = 0$ contribute nothing to $E_{\text{pre}}(t)$ or $\sum_j W_{ij} h_j(t-1)$, 16-neuron bitmap tile skipping remains bit-identical ($0.00\text{e+00}$ in FP64) to dense matrix-vector multiplication, given fixed summation order. For independent centered birth weights and fixed inputs, current variance is proportional to $(E_{\rm pre}-h_i(t-1)^2)/(1+E_{\rm pre})$ because self-edges are absent. The sparse four-wire fixture in \texttt{tests/test\_anti\_crutch\_v94.py} probes $N=48,128,512$ with a constructed rule. Correlated learned weights need not satisfy the birth calculation.

\paragraph{3. Vertex Cell $C_\theta$ and Unlabeled Dendritic Local Messenger $\delta_i$.}
Each awake vertex $i \in \mathcal{A}_t$ observes an 8-D local state $\mathbf{x}_i^{(C)} = (u_i, I_i, x_i^{\text{ext}}, h_{i,t-1}, r_i, \Delta E_{\text{blood}}, E_{\text{blood}}, 1)^\top$, where $x_i^{\text{ext}} = 0$ for internal nodes $i \ge N_{\text{bnd}}$ and the dimensionless bloodstream scalars are $\Delta E_{\text{blood}}(t) = \tanh(\Delta e_{t-1} / s_\Delta)$ and $E_{\text{blood}}(t) = \tanh(E_{\text{live}}(t-1)/E_{\text{ref}} - 1)$ ($E_{\text{ref}}=55.0$; $s_\Delta = 1.0$ in 2D physics and \texttt{Hand16-3D}, $1.5$ in \texttt{Quad8-3D}). Here $E_{\text{live}}$ is the available reserve. In 3D it is a bounded score accumulator, described below. The implementation clips sigmoid and tanh arguments to $[-16,16]$ and uses exponential and linear softplus tails outside that interval. Evaluating the single-hidden-layer SiLU micro-circuit $\mathbf{o} = W_2^{(C)}\,\mathrm{SiLU}(W_1^{(C)}\mathbf{x}_i^{(C)})$ ($8 \to H_c \to 6$ in \texttt{v9.1}; $8 \to H_c \to 7$ in \texttt{v9.3--v9.4}) yields:
\begin{equation}
  \begin{aligned}
    {[\lambda_i,\, d_i,\, \theta_i,\, \sigma_i^{\text{n}},\, \gamma_i,\, \tau_i^{\text{tr}}]} &=
    \big[\sigma(o_0),\, o_1,\, \mathrm{softplus}(o_2),\, 0.25\sigma(o_3),\, \sigma(o_4),\, o_5\big], \\
    \delta_i &= \tanh(o_6)\quad (\text{\texttt{dendrite} arm}), \qquad \delta_i \equiv 0\quad (\text{\texttt{no\_dendrite} arm}).
  \end{aligned}
  \label{eq:vertex}
\end{equation}
Here $\delta_i \in (-1, 1)$ is an unlabeled single-scalar somatic-to-synapse dendritic messenger (with zero hardcoded $x_i^{\text{ext}} - I_i$ subtraction), clamped to zero at compile time (\texttt{-DSD94\_NO\_DENDRITE=1}) in the \texttt{no\_dendrite} control, which has equal parameter count at fixed $H$. Membrane potential, dead-zone sparse activation, and firing-rate EMA update via counter-based pseudorandom Gaussian noise $\varepsilon_{i,t} = \mathcal{N}(\text{uid}_i, t+1)$:
\begin{equation}
  u_i' = \mathrm{clamp}_{[-5,5]}\!\big((1 - \lambda_i)u_i + d_i + \sigma_i^{\text{n}}\varepsilon_{i,t}\big), \quad
  h_i' = \begin{cases}
    \tanh(u_i' - \theta_i), & u_i' > \theta_i, \\
    \tanh(u_i' + \theta_i), & u_i' < -\theta_i, \\
    0, & |u_i'| \le \theta_i,
  \end{cases} \quad
  r_i' = \gamma_i r_i + (1 - \gamma_i)|h_i'|.
  \label{eq:membrane}
\end{equation}
Boundary vertices emit $h_i'$ directly to physical actuators without any separate $G_\omega$ gate.

\paragraph{4. Signed Directed Edge Cell $L_\phi$ and Exact Neutral Gene Duplication.}
Every awake directed synapse $(j \to i)$ ($i, j \in \mathcal{A}_t, i \neq j$) updates a signed weight clipped to $W_{ij} \in [-4, 4]$ and two unlabeled states $S_{1,ij}, S_{2,ij} \in [-4, 4]$ (born $0$). In \texttt{v9.3--v9.4}, $L_\phi$ ($10 \to H_l \to 3$; $9 \to H_l \to 3$ without $\delta_i$ in \texttt{v9.1}) evaluates $\mathbf{p} = W_2^{(L)}\,\mathrm{SiLU}(W_1^{(L)}\mathbf{x}_{ij}^{(L)})$ on $\mathbf{x}_{ij}^{(L)} = (h_{j,t-1}, h_i', u_i', I_i, \delta_i, W_{ij}, S_{1,ij}, S_{2,ij}, \Delta E_{\text{blood}}, 1)^\top$:
\begin{equation}
  [\Delta \tilde{W}_{ij},\, \Delta S_{1,ij},\, \Delta S_{2,ij}] = 0.25\tanh(\mathbf{p}), \qquad
  W_{ij}' = \mathrm{clamp}_{[-4,4]}\!\big(W_{ij} + \alpha_{\mu\text{P}}(t)\,\Delta \tilde{W}_{ij}\big),
  \label{eq:edge}
\end{equation}
with $S_{m,ij}' = \mathrm{clamp}_{[-4,4]}(S_{m,ij} + \Delta S_{m,ij})$ for $m \in \{1,2\}$ (in \texttt{v9.1}, $\alpha_{\mu\text{P}} \equiv 1$ and $\Delta \tilde{W}_{ij} = 0.10\tanh(p_0)$). Total genome size is $|\Theta| = 4(14 H_c + 12 H_l)$ bytes in \texttt{v9.1} ($1{,}040\text{ B}$ at $H_c=H_l=10$) and $|\Theta| = 4(15 H_c + 13 H_l)$ bytes in \texttt{v9.3--v9.4} ($1{,}120\text{ B}$ at $H_c=H_l=10$, scaling to $2{,}240$, $4{,}480$, and $8{,}960\text{ B}$ for $H \in \{20, 40, 80\}$). When outer evolution tests neutral gene duplication ($H \to 2H$), \texttt{duplicate\_2x} copies $W_1[0..H-1]$, jitter-clones $W_1[H..2H-1] \leftarrow W_1[0..H-1] + \epsilon_{\text{jit}}\mathcal{N}(0,1)$ ($\epsilon_{\text{jit}}=0.05$) to break symmetry, and zeros new output columns $W_2[\cdot, H..2H-1] \equiv 0$, preserving the original output at duplication.

\paragraph{5. Neurogenesis and Extensive (\texttt{v9.3}) vs.\ Event-Driven (\texttt{v9.4}) Cortical ATP.}
After edge updates, if the highest-trophic awake parent $p^* = \arg\max_{i \in \mathcal{A}_t} \tau_i^{\text{tr}}$ satisfies $\tau_{p^*}^{\text{tr}} > 0$, a dormant slot $k \ge N_{\text{bnd}}$ exists, and available energy $E_{\text{live}}$ covers mitosis construction cost, the highest-UID dormant cell $k$ awakens (parent ties also favor higher UID) with incoming weights from awake $m\ne k$ $W_{k,m} = 0.5 W_{p^*,m} + \sigma_{\text{mit}}\mathcal{N}(\text{uid}_k,\text{uid}_m)$ ($\sigma_{\text{mit}}=0.05$ in \texttt{v9.1}; $0.15$ under $O(1)$ Activity-$\mu$P in \texttt{v9.3--v9.4}) and \textbf{exact zero outgoing weights $W_{m,k} \equiv 0$}, ensuring $0.00\text{e+00}$ immediate motor shock at the emission already computed. Chronically silent internal cells ($h_i'=0, r_i' < 10^{-3}, \tau_i^{\text{tr}} < -2.0$) return to dormancy via apoptosis, yielding the post-mitosis/apoptosis active node set $\mathcal{A}_t^+$ with $N_{\text{hid}}^+(t) = |\{i \in \mathcal{A}_t^+ : i \ge N_{\text{bnd}}\}|$ awake internal interneurons.

In \texttt{v9.1} and \texttt{v9.3}, brain metabolism deducted an \emph{extensive} per-cell and all-to-all active-edge tax from available energy every tick:
\begin{equation}
  \mathrm{ATP}_{\text{ext}}(t) = c_{\text{mit}}\mathbb{I}_{\text{mit}} + c_{\text{cell}} N_{\text{hid}}^+(t) + c_{\text{spike}}\sum_{i \in \mathcal{A}_t} |h_i'(t)| + c_{\text{syn}} |\mathcal{A}_t|\big(|\mathcal{A}_t| - 1\big),
  \label{eq:atp_ext}
\end{equation}
with $(c_{\text{cell}}, c_{\text{spike}}, c_{\text{syn}}, c_{\text{mit}}) = (8\times 10^{-4}, 10^{-3}, 3\times 10^{-6}, 6.0)$ in \texttt{v9.1} and amortized $(5\times 10^{-4}, 10^{-3}, 3\times 10^{-6}, 0.25)$ in \texttt{v9.3}. Eq.~\eqref{eq:atp_ext} charges $c_{\text{cell}} N_{\text{hid}}^+$ unconditionally on quiet hidden cells and charges quadratic $O(|\mathcal{A}_t|^2)$ synaptic cost even when presynaptic neurons sit silent inside their dead zone ($h_{j,t-1} = 0$). \texttt{StreamDNA v9.4} (\texttt{core/streamdna\_v94.hpp}) replaces Eq.~\eqref{eq:atp_ext} with \textbf{pool-normalized intensive event-driven synaptic ATP}:
\begin{equation}
  \begin{aligned}
    \mathrm{ATP}_{\text{v9.4}}(t) &= c_{\text{mit}}^{\text{eff}}\mathbb{I}_{\text{mit}}
      + (24\,c_{\text{cell}})\frac{N_{\text{hid}}^+(t)}{\max(1, N_{\max} - N_{\text{bnd}})} \\
      &\quad + (48\,c_{\text{spike}})\frac{\sum_{i \in \mathcal{A}_t} |h_i'(t)|}{\max(1, |\mathcal{A}_t^+|)}
      + (2304\,c_{\text{syn}})\frac{N_{\text{fire}}(t-1)}{\max(1, |\mathcal{A}_t^+|)},
  \end{aligned}
  \label{eq:atp_v94}
\end{equation}
where the v9.3 rate coefficients are retained, $c_{\text{mit}}^{\text{eff}} = 0.25 \cdot \frac{24}{\max(24, N_{\max}-N_{\text{bnd}})}$ and $N_{\text{fire}}(t-1) = \sum_{j=0}^{N_{\max}-1} \mathbb{I}[h_j(t-1) \neq 0]$. We distinguish two biophysical principles in Eq.~\eqref{eq:atp_v94}. First, following Attwell and Laughlin~\cite{attwell2001energy}, signaling ATP is \emph{event-driven}: neurons inside their dead zone ($h_i'=0, h_{j,t-1}=0$) trigger zero action-potential or presynaptic vesicle-release cost, and resting hidden maintenance is small ($24\,c_{\text{cell}} = 0.012/\text{tick}$ at full pool occupancy vs.\ $0.105/\text{tick}$ body basal drain). Second, whereas adding physical neurons across biological species increases absolute whole-brain caloric demand, normalizing Eq.~\eqref{eq:atp_v94} by pool capacity and $|\mathcal{A}_t^+|$ holds the organ-level metabolic scale $O(1)$ across $N_{\max} \in [48, 256]$ with reference counts 24 and 48. The coefficient 2304 is $48^2$, distinct from the 2256 non-self edges among 48 nodes. The event term is a price model. The implementation still evaluates plasticity on all awake directed edges, including those with silent inputs.

\section{\texorpdfstring{Six-Stage Physical Ecology (\texttt{World2DV9}) and Verification Protocol}{Six-Stage Physical Ecology (World2DV9) and Verification Protocol}}

\subsection{2D Ecology, Energy Accounting and Terminal Toxin Settlement}
The six stages use a 2D capsule simulator with a $16\times16$ damped acoustic grid. The audit checks the focal organism's energy ledger each tick and after terminal settlement. Ingestion includes settled toxins. Respawn, external forces and digestion make the environment an open system. The residual is
\begin{equation}
  E_{\text{err}}(t) = \Big|\big(E_0 + E_{\text{ing}}(t) - E_{\text{basal}}(t) - E_{\text{musc}}(t) - E_{\text{brain}}(t) - E_{\text{dmg}}(t) - c_{\text{repro}} N_{\text{repro}}(t)\big) - E_{\text{raw}}(t)\Big|,
  \label{eq:energy_err}
\end{equation}
The maximum on v9.4 primary plastic runs is approximately $3.514\times10^{-12}$. We use $\Delta L_\phi=F_{\rm plastic}-F_{\rm disabled}$ for score contrasts against zeroed edge updates. The search objective combines net intake after costs (before reproduction transfers), a reproduction bonus and a survival term,
\begin{equation}
  F_{\text{phys}} = \Delta E_{\text{net}} + 25.0\,N_{\text{repro}} + 0.005\,T_{\text{alive}},
  \label{eq:fitness}
\end{equation}
with birth reserve $E_0 = 55.0$, body basal drain $0.105/\text{tick}$, asexual reproduction threshold $108.0$ (cost $c_{\text{repro}} = 35.0$), and $1{,}200$-tick horizon ($32$ optic/chemical/proprioceptive/touch/acoustic sensors + $8$ propulsion/turning/limb/gripper/vocal actuators $= 40$ boundary wires):
\begin{itemize}
  \item \textbf{Stage 1 (Tidepool, $20\times 20\text{ m}$)}: 16 nutrients and 16 one-tick toxins with per-life rotated chemical/RGB axes and $0.03$ tidepool drift, testing online sensorimotor unscrambling under 40-wire birth permutation.
  \item \textbf{Stage 2 (Delayed Poison $\tau \in [10, 200]$ + Balanced 4-Quadrant Visual XOR + Occlusion)}: Four static boulders occlude vision. Digestion delay uses a per-world base with per-item jitter of up to ten ticks, clipped to $[10,200]$. Each eligible item has probability 0.20 of odor camouflage. Its color encodes two signs in a rotated basis with class given by their product times a per-life sign.
  \item \textbf{Stage 3 (Randomized Morphology, Polarity Flips, Predator \& Tick-220 Injury, $24\times 24\text{ m}$)}: Per-life randomized capsule scale, aspect ratio, limb reach, $\pm 1$ muscle polarity flips, fleeing prey, a pursuing predator, and acute mid-life actuator impairment at tick $220$.
  \item \textbf{Stage 4 (Rigid-Body Tools, Armored Shells \& Deep U-Alcove)}: Movable elongated tool capsules, 4 solo-crushable armored shells, seasonal nutrient modulation, and a narrow U-shaped stone alcove (\texttt{gap} $= 0.84\text{ m} < 1.224\text{ m}$ minimum torso width).
  \item \textbf{Stage 5 (Cross-Morphology Surviving Experienced Elders)}: Two conspecific elders with distinct morphologies can forage and adapt for $180$ prewarm ticks before the focal newborn spawns, audited via a shared-world 3-arm control (\texttt{Experienced Elder} vs.\ reinitialized \texttt{Naive Peer} vs.\ \texttt{Absent Peer}).
  \item \textbf{Stage 6 (Shared-Air 2D Wave Acoustics \& Uniform-Fracture Cooperative Prey)}: Continuous vocalization propagates across the $16\times 16$ damped wave grid ($\text{ear} = \text{peers} + \text{self}$) alongside two heavy armored prey (\texttt{mass} $= 14.0$, \texttt{fracture\_impulse} $= 12.6$).
\end{itemize}

\paragraph{Closing the \texttt{v9.1} Stomach-Death Truncation Exploit and \texttt{v9.4} Sensory Realism.}
Our 256-world mechanistic re-audit of \texttt{v9.1} revealed that blind high-thrust \texttt{true\_ballistic\_cruise} policies achieved median fitness $< -61$ on Stages 3--6 yet inflated their mean via a heavy-tailed ``eat--reproduce--die'' lottery while undigested negative stomach toxins were discarded upon death. From \texttt{v9.2/v9.3} onward, \texttt{World2DV9} settles \emph{all} remaining negative stomach payloads into $\Delta E_{\text{net}}$ both upon agent death and at episode horizon (\texttt{finalize\_horizon\_stomach()}). In v9.4, ballistic means on S3--S6 range from $-104.22$ to $-68.73$ and medians from $-94.27$ to $-84.55$. Bilateral chemical attenuation changes from $(1+0.08d^2)^{-1}$ to $(1+0.35d^2)^{-1}$. The bundled changes preclude attribution to settlement alone.

\subsection{\texorpdfstring{Fused \texttt{sm\_120} CUDA Evolution and Paired Duplication Gate}{Fused sm\_120 CUDA Evolution and Paired Duplication Gate}}
The v9.3 and v9.4 CUDA searches use a block per simulated life and a diagonal covariance adaptation strategy related to separable CMA-ES~\cite{ros2008simple}. Each parity receipt includes seven fixtures. Across world fixtures the reported maximum absolute fitness discrepancy is below $2.88\times10^{-4}$ and relative weight-change discrepancy below $9.98\times10^{-6}$. These short probes do not establish long-horizon numerical identity.

The reported v9.4 population is 96 (the runner default is 512). The reference schedule screens on eight worlds, five current and three rotating earlier stages after S1. Defaults are 200 generations on S1--S4 and 160 on S5--S6. Every 20 generations and at termination, the top 31 candidates and the search mean compete on 64 worlds. Up to 15 archived winners and the final mean compete on 128 worlds. A plateau can trigger a doubling proposal with 80 further generations by default. Acceptance requires mean paired gain above 0.50 on 128 fresh mixed worlds and $\bar{\Delta}-1.2816\,s_\Delta/\sqrt{128}>0$, a nominal one-sided normal lower bound. This comparison includes additional optimization.

\section{\texorpdfstring{Results I: $32\times$ Deployment Power Laws (\texttt{v7.1}) and Two-Cell Ablation (\texttt{v8.0})}{Results I: 32x Deployment Power Laws (v7.1) and Two-Cell Ablation (v8.0)}}

\begin{figure}[!htbp]
  \centering
  \includegraphics[width=0.99\linewidth]{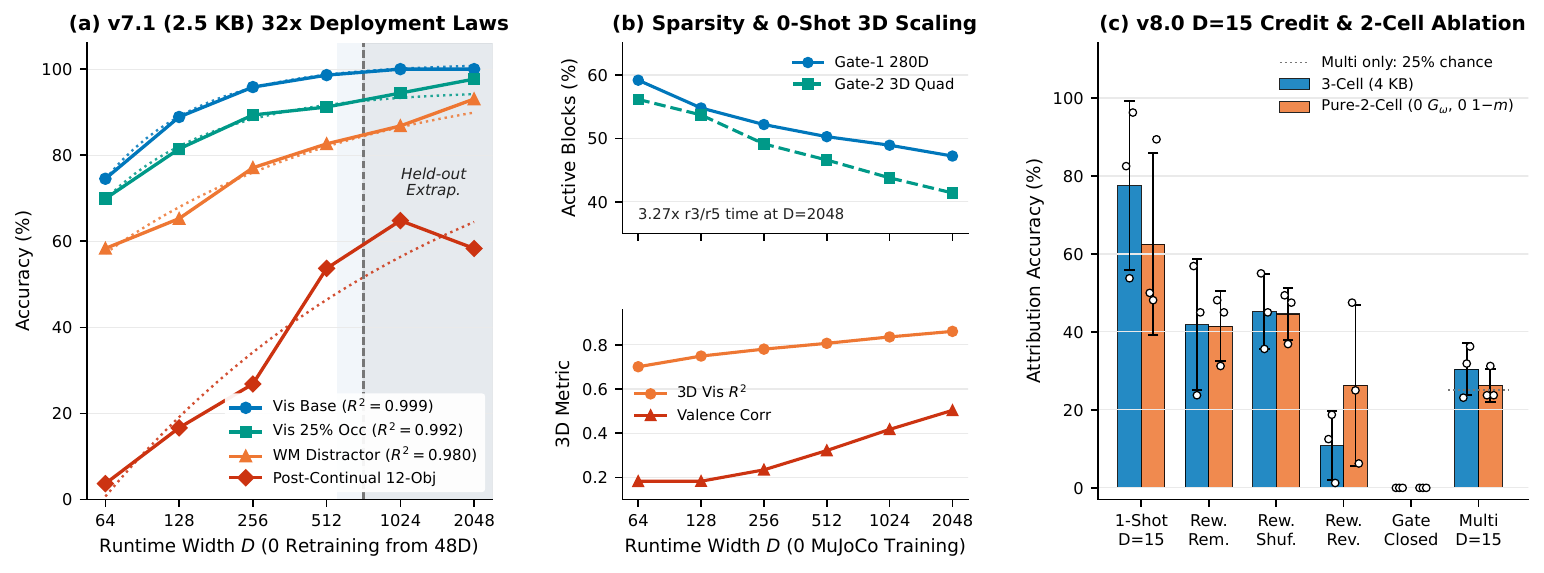}
  \caption{\textbf{Foundational Zero-Retrain Width Scaling (\texttt{v7.1}) and Two-Cell Scaffold Ablation (\texttt{v8.0}) in IEEE-754 FP64 (\texttt{allocs = 0}, $n=3$ unfiltered seeds, $\text{ddof}=1$).} \textbf{(a)} Widening frozen $2{,}560\text{ B}$ \texttt{v7.1} $32\times$ ($D = 64 \to 2{,}048$) follows saturating power laws fit on $D \le 512$ and extrapolated to $D \in \{1024, 2048\}$ (shaded). Legend $R^2$ values use all six widths. \textbf{(b)} Top: monotonic block self-sparsification ($3.27\times$ timing ratio at $D=2048$). Bottom: zero-shot 3D MuJoCo quadruped dynamics scaling. \textbf{(c)} \texttt{v8.0} ($4{,}096\text{ B}$, \texttt{L3\_Wide}) leak-free $D=15$ one-shot credit assignment, four negative controls, 14 intervening distractors on the multi-cue task, and \texttt{Pure-2-Cell} ablation (bars: mean $\pm$ SD; white circles: individual evolutionary seeds).}
  \label{fig:v71_v80}
\end{figure}

\paragraph{$32\times$ Zero-Retrain Width Scaling (\texttt{StreamDNA v7.1}, Figure~\ref{fig:v71_v80}a--b).}
Evaluating frozen \texttt{v7.1 G1-r5} ($2{,}560\text{ B}$, evolved solely on $48\text{D}$ streams) across $D \in \{64, 128, 256, 512, 1024, 2048\}$ ($36$ blind FP64 lives/width, \texttt{allocs = 0}) gives descriptive fits across all six widths of the form $y(D) = y_\infty - c D^{-\alpha}$: \texttt{Vis\_Base} rises $74.5\% \to 100.0\%$ ($R^2 = 0.9994$, held-out $D \in \{1024, 2048\}$ MAE $0.004$), $25\%$-occluded \texttt{Vis\_Occluded} rises $69.9\% \to 97.7\%$ ($R^2 = 0.9916$), mid-delay distractor working memory \texttt{WM\_Dist} climbs $58.3\% \to 93.1\%$ ($+34.8\text{ pp}$, $R^2 = 0.9804$, MAE $0.017$), and 12-object opposite-sign continual \texttt{PostRd\_Hard} improves from $3.7\%$ to $64.8\%$ at $D=1024$ ($58.3\%$ at $D=2048$, $R^2 = 0.9266$). Across the $32\times$ sweep, active 16-neuron block usage self-sparsifies monotonically ($59.2\% \to 47.2\%$), delivering a \textbf{$3.27\times$ C++ FP64 timing ratio} at $D=2048$ ($55.2$ vs.\ $180.3\text{ ms/tick}$ against denser companion \texttt{G1-r3}; $3.24\text{ ms/tick}$ inference). This compares different genomes and does not isolate skipping. Deployed zero-shot into \textbf{3D MuJoCo quadruped dynamics} (\texttt{L2 \{164, D\}}), the same perception-evolved genome scales 3D visual prediction \texttt{VisR2} $+0.701 \to +0.861$ ($R^2 = 0.997$) and \texttt{ValCorr} $+0.183 \to +0.504$ while self-sparsifying ($56.1\% \to 41.4\%$), but records $0.0\%$ closed-loop $9\times 9$ canyon traversal and a $D \approx 1\text{--}2$ tick delayed-attribution horizon ($57.8\% \to 27.8\% \to 24.4\%$ for delays $1,2,3$ in G1-r5 across three seeds, versus $64.4\%,34.4\%,23.1\%$ in the separate Route-B seed $101$).

\paragraph{Delayed Attribution and \texttt{Pure-2-Cell} Viability (\texttt{StreamDNA v8.0}, Table~\ref{tab:v8} \& Figure~\ref{fig:v71_v80}c).}
Each one-shot probe presents a fatal and a neutral action once each in random order. Success requires avoiding the fatal action and scoring the neutral one higher by more than 0.02. Reward reversal swaps the outcomes. Closing output forces failure by design. The separate four-way multi-cue task uses $D-1$ intervening distractors.

In \texttt{v8.0} ($4{,}096\text{ B}$, $120$ blind FP64 lives/geometry), DNA-learned local dual eligibility traces overcome \texttt{v7.1}'s single-tick credit horizon on leak-free $D=15$ one-shot attribution: \texttt{3-Cell} reaches $77.5 \pm 21.7\%$ on \texttt{L3\_Wide} (seed \texttt{303} peak $98.8\%$ on \texttt{L3\_Std} and \texttt{L4\_Deep}), dropping to $41.9\% / 45.2\%$ when rewards are removed or shuffled, falling to $10.8 \pm 8.9\%$ ($0.0\%$ on \texttt{S303 L3\_Std/L4\_Deep}) under outcome reversal, and falling to $0.0\%$ when the output gate closes. Ablating \emph{both} $(1-m)$ consolidation and $G_\omega$ (\textbf{\texttt{Pure-2-Cell}}) achieves $62.5 \pm 23.3\%$ on \texttt{L3\_Wide} (seed \texttt{303} reaching $95.0\% \to 1.9\%$ reversed on \texttt{L3\_Std} and $94.4\% \to 3.1\%$ on \texttt{L4\_Deep}, $0.0\%$ gate closed, with $31.6\text{--}45.4\%$ active fractions vs.\ $48.4\text{--}57.0\%$), showing above-control performance with cold-start seed variance ($\pm 23.3\text{--}32.1\text{ pp}$) and weak multi-cue performance ($24.4\text{--}31.7\%$).

\begin{table}[!htbp]
\centering
\caption{\textbf{\texttt{StreamDNA v8.0} Leak-Free $D=15$ Attribution and \texttt{Pure-2-Cell} Scaffold Ablation} ($4{,}096\text{ B}$, IEEE FP64, unfiltered $n=3$ outer seeds, $\text{ddof}=1$, $120$ blind lives/geometry, \texttt{runtime\_allocs = 0}).}
\label{tab:v8}
\resizebox{\linewidth}{!}{%
\begin{tabular}{@{}llccccccc@{}}
\toprule
Arm & Runtime Geometry & \texttt{1-Shot D=15} (\texttt{S303}) & Rew.\ Rem. & Rew.\ Shuf. & Rew.\ Rev.\ (\texttt{S303}) & Gate Closed & Multi \texttt{D15/D36} & Active \\
\midrule
\texttt{3-Cell} & \texttt{L3\_Std \{20,64,64\}} & $75.4 \pm 28.4\%$ ($98.8\%$) & $44.8\%$ & $45.4\%$ & $\mathbf{12.7\%}$ ($\mathbf{0.0\%}$) & $\mathbf{0.0\%}$ & $31.5\% / 29.8\%$ & $54.9\%$ \\
\texttt{3-Cell} & \texttt{L3\_Wide \{20,128,128\}} & $\mathbf{77.5 \pm 21.7\%}$ ($96.2\%$) & $41.9\%$ & $45.2\%$ & $\mathbf{10.8\%}$ ($1.2\%$) & $\mathbf{0.0\%}$ & $30.4\% / 29.6\%$ & $57.0\%$ \\
\texttt{3-Cell} & \texttt{L4\_Deep \{20,64,64,64\}} & $75.4 \pm 28.4\%$ ($98.8\%$) & $45.0\%$ & $45.4\%$ & $\mathbf{12.3\%}$ ($\mathbf{0.0\%}$) & $\mathbf{0.0\%}$ & $31.7\% / 29.4\%$ & $48.4\%$ \\
\midrule
\texttt{Pure-2-Cell} & \texttt{L3\_Std \{20,64,64\}} & $59.6 \pm 32.1\%$ ($\mathbf{95.0\%}$) & $38.1\%$ & $40.0\%$ & $\mathbf{21.5\%}$ ($\mathbf{1.9\%}$) & $\mathbf{0.0\%}$ & $25.4\% / 26.9\%$ & $\mathbf{31.6\%}$ \\
\texttt{Pure-2-Cell} & \texttt{L3\_Wide \{20,128,128\}} & $62.5 \pm 23.3\%$ ($89.4\%$) & $41.5\%$ & $44.6\%$ & $\mathbf{26.2\%}$ ($6.2\%$) & $\mathbf{0.0\%}$ & $26.2\% / 24.4\%$ & $\mathbf{37.5\%}$ \\
\texttt{Pure-2-Cell} & \texttt{L4\_Deep \{20,64,64,64\}} & $61.7 \pm 28.7\%$ ($94.4\%$) & $38.1\%$ & $40.6\%$ & $\mathbf{19.8\%}$ ($\mathbf{3.1\%}$) & $\mathbf{0.0\%}$ & $25.4\% / 28.1\%$ & $\mathbf{45.4\%}$ \\
\bottomrule
\end{tabular}}
\end{table}

\section{\texorpdfstring{Results II: From \texttt{v9.1} Phylogeny to Activity-$\mu$P and Dendritic Signaling (\texttt{v9.3})}{Results II: From v9.1 Phylogeny to Activity-muP and Dendritic Signaling (v9.3)}}

\subsection{\texorpdfstring{\texttt{StreamDNA v9.1}: Six-Stage Phylogeny, Gene Duplication, and Diagnostic Limits}{StreamDNA v9.1: Six-Stage Phylogeny, Gene Duplication, and Diagnostic Limits}}
\begin{figure}[!htbp]
  \centering
  \includegraphics[width=0.99\linewidth]{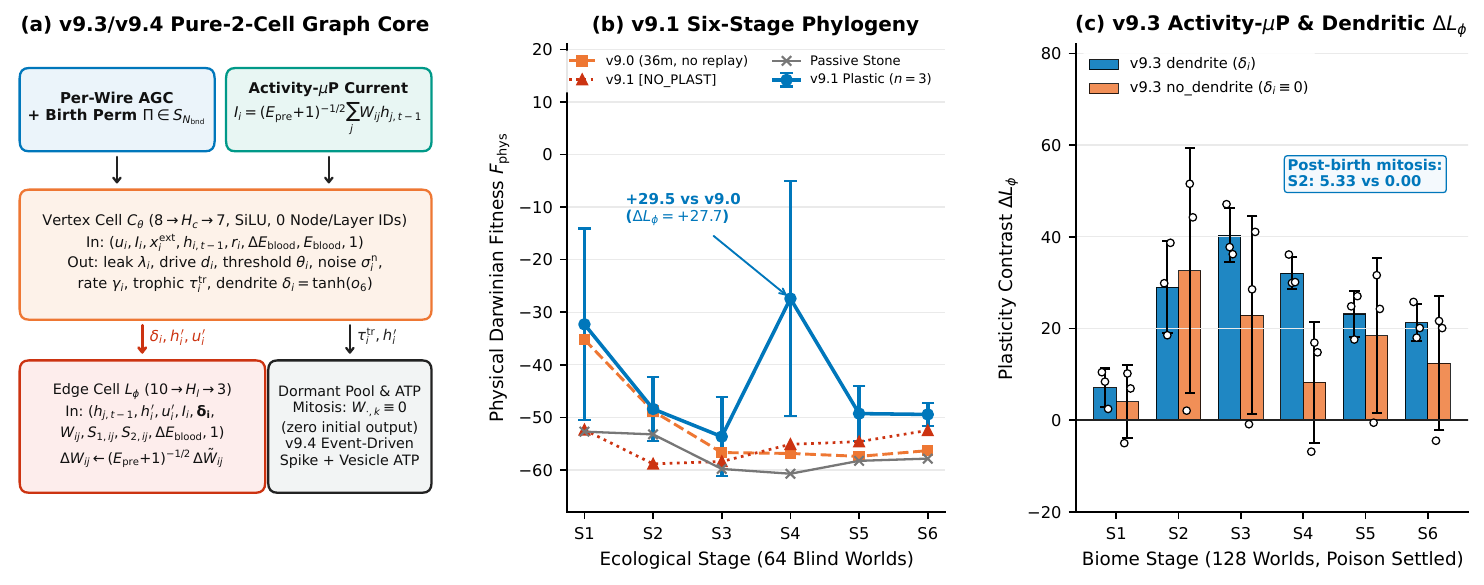}
  \caption{\textbf{Index-Symmetric \texttt{Pure-2-Cell} Architecture, \texttt{v9.1} Six-Stage Phylogeny, and \texttt{v9.3} Activity-$\mu$P Dendritic Dual-Arm Ablation.} \textbf{(a)} \texttt{StreamDNA v9.3/v9.4} core combining per-wire Receptor AGC, all-wire birth permutation $\Pi$, Activity-$\mu$P scaling $(E_{\text{pre}}+1)^{-1/2}$, vertex cell $C_\theta$ ($8 \to H_c \to 7$) emitting trophic $\tau_i^{\text{tr}}$ and unlabeled single-scalar dendritic scalar $\delta_i = \tanh(o_6)$, and directed edge cell $L_\phi$ ($10 \to H_l \to 3$). \textbf{(b)} \texttt{v9.1} vs.\ \texttt{v9.0} six-stage trajectory ($n=3$, $64$ blind worlds). \textbf{(c)} \texttt{v9.3} paired dual-arm online plasticity contrast $\Delta L_\phi$ across $128$ poison-settled blind FP64 worlds (\texttt{dendrite} vs.\ \texttt{no\_dendrite}, bars: mean $\pm$ SD; circles: individual seeds).}
  \label{fig:v91_v93}
\end{figure}

Removing all coordinate tags and layer scaffolds in \texttt{v9.0} ($36\times 36\text{ m}$ Stage 3--6 arenas, zero backward replay) yielded strong online learning on Stages 1--2 ($\Delta L_\phi = +20.77, +10.65$) but $0.00$ reproduction and near-zero plasticity ($\Delta L_\phi \in [-0.55, +0.43]$) on Stages 3--6. Calibrating Stage 3--6 encounter density ($24\times 24\text{ m}$, $0.03$ drift) and rotating backward replay in \texttt{v9.1} ($\text{pop}=512$, frozen \texttt{core/streamdna\_v9.hpp}, $64$ blind FP64 worlds/seed; Figure~\ref{fig:v91_v93}b) unlocked positive cohort-mean reproduction ($0.15\text{--}0.61/\text{life}$) and online plasticity ($\Delta L_\phi > 0$) across all six stages: \texttt{S1} $-32.30 \pm 18.23$ ($\Delta L_\phi = +20.07$), \texttt{S2} $-48.41 \pm 6.13$ ($+10.45$), \texttt{S3} $-53.67 \pm 7.56$ ($+4.73$), \texttt{S4} $-27.40 \pm 22.39$ ($+29.47$ over \texttt{v9.0}, $\Delta L_\phi = +27.73$, with $1{,}040\text{ B}$ \texttt{S202} gaining $+26.24$ in the joint pool and hidden-count contrast \texttt{n64h8} vs.\ \texttt{n48h0}), \texttt{S5} $-49.29 \pm 5.26$ ($+5.34$), and \texttt{S6} $-49.45 \pm 2.13$ ($+3.03$). While \texttt{S202} remained compact at $1{,}040\text{ B}$ across all six stages, \texttt{S303}'s third duplication and subsequent optimization ($4{,}160 \to 8{,}320\text{ B}$, $H = 40 \to 80$) improved blind Stage-6 fitness by $+9.66$ ($-61.43 \to -51.77$; reproduction $0.03 \to 0.14$), and final Stage-6 cohort means exceeded \texttt{passive\_stone} and \texttt{[NO\_PLAST]} across $6/6$ backward-retention biomes. Transferred zero-shot into unseen 3D MuJoCo ($n=128$ paired FP64 episodes), the three v9.1 S6 checkpoints and a selected S4 seed 202 achieved positive score contrasts in \texttt{Hand16-3D} ($4/4$ $\Delta L_\phi > 0$, all Wilcoxon $p \le 1.98\times 10^{-9}$, up to $+50.18$ on \texttt{S101}) and $3/4$ positive $\Delta L_\phi$ in \texttt{Quad8-3D} ($p \le 2.84\times 10^{-3}$).

However, two diagnostic audits of \texttt{v9.1} isolated four structural bottlenecks that motivated \texttt{v9.3}:
(1) in \texttt{Exam B} ($N_{\rm bnd}=48$), S4 seed 202 had a mean per-episode silence-to-active output RMS ratio of $0.053$ versus $2.223$ averaged over three random genomes. Its last-quarter prediction cosine was $0.00016\pm0.00470$ across episodes. The three S6 seeds averaged $-0.002\pm0.004$ across seeds. We hypothesized that a direct somatic message might help,
(2) no post-birth mitosis was reported in the primary v9.1 audits at $c_{\rm mit}=6$,
(3) the three early accepted duplications lost $10.72,4.09,1.46$ points on blind S1, S2 and S3 respectively, and
(4) undigested stomach toxins were truncated on death, inflating blind ballistic means.
In an isolated 16-D continuous sensory stream verification prior to full phylogeny (\texttt{verify\_v92\_h2.json}, $n=3$ seeds, \texttt{allocs = 0}), the separately optimized v9.2 dendrite arm reached $Q4$ prediction cosine of $0.9995 \pm 0.0001$ ($R^2 = 0.9989 \pm 0.0003$; \texttt{[NO\_PLAST]} cosine $-0.0004$), versus $0.9969\pm0.0043$ with the messenger disabled. This probe scores pre-observation current on a different task from Exam B, with activity normalization holding zero-retrain cosine above $0.9995$ from $N=32$ to $N=256$ (whereas \texttt{no\_dendrite} collapsed to $R^2 = -93.4$ at $N=16$ with no initial hidden nodes).

\subsection{\texorpdfstring{\texttt{StreamDNA v9.3}: Paired Dual-Arm Activity-$\mu$P Phylogeny and the Head-Tax Bottleneck}{StreamDNA v9.3: Paired Dual-Arm Activity-muP Phylogeny and the Head-Tax Bottleneck}}
Incorporating death/horizon stomach-toxin settlement, Complete Activity-$\mu$P (Eq.~\eqref{eq:mup_cur}), amortized mitosis ($c_{\text{mit}}=0.25$), and the paired $128$-world duplication gate, \texttt{StreamDNA v9.3} (\texttt{192f206}) ran a controlled dual-arm phylogeny (\texttt{dendrite} vs.\ \texttt{no\_dendrite} $\times$ seeds \texttt{101, 202, 303}, $\text{pop}=96$, audited across $128$ unseen FP64 worlds/stage, $\max|E_{\text{err}}| \le 4.45\times 10^{-12}$; Table~\ref{tab:v93_v94} top \& Figure~\ref{fig:v91_v93}c).

\begin{table}[!htbp]
\centering
\caption{\textbf{Dual-Arm Six-Stage Blind Phylogeny Across \texttt{StreamDNA v9.3} (Extensive Cell Tax) and \texttt{v9.4} (Event-Driven Synaptic ATP)} (Unfiltered $n=3$ outer seeds \texttt{101, 202, 303}, $\text{ddof}=1$, $128$ unseen IEEE-754 FP64 worlds/stage, mandatory 40-wire birth permutation, poison-settled death accounting, \texttt{runtime\_allocs = 0}).}
\label{tab:v93_v94}
\resizebox{\linewidth}{!}{%
\begin{tabular}{@{}llcccccc@{}}
\toprule
& & \multicolumn{3}{c}{Dendrite} & \multicolumn{3}{c}{No dendrite} \\ \cmidrule(lr){3-5}\cmidrule(lr){6-8}
Stage & Stone / Spin / Ballistic & Fitness & $\Delta L_\phi$ & Awake / Mit ($H$) & Fitness & $\Delta L_\phi$ & Awake / Mit ($H$) \\
\midrule
\textbf{v9.3 S1} & $-52.74 / -53.37 / -51.89$ & $-44.44 \pm 5.22$ & $+7.11 \pm 4.16$ & $48.0 / \mathbf{5.33}$ (\texttt{20,10,10}) & $\mathbf{-39.58 \pm 10.31}$ & $+4.04 \pm 8.00$ & $45.2 / 0.13$ (\texttt{10,10,10}) \\
\textbf{v9.3 S2} & $-53.00 / -53.93 / -64.61$ & $\mathbf{-56.79 \pm 2.76}$ & $+29.03 \pm 10.10$ & $48.0 / \mathbf{5.33}$ (\texttt{20,10,10}) & $-59.48 \pm 12.27$ & $\mathbf{+32.63 \pm 26.70}$ & $40.9 / 0.00$ (\texttt{10,20,10}) \\
\textbf{v9.3 S3} & $-61.27 / -70.25 / -104.30$ & $\mathbf{-63.17 \pm 3.62}$ & $\mathbf{+40.35 \pm 5.90}$ & $48.0 / \mathbf{5.33}$ (\texttt{20,10,10}) & $-65.88 \pm 3.27$ & $+22.92 \pm 21.53$ & $42.4 / 0.00$ (\texttt{10,20,10}) \\
\textbf{v9.3 S4} & $-59.74 / -66.89 / -83.07$ & $\mathbf{-60.33 \pm 3.77}$ & $\mathbf{+32.06 \pm 3.52}$ & $48.1 / \mathbf{5.34}$ (\texttt{20,10,10}) & $-67.85 \pm 1.18$ & $+8.29 \pm 13.16$ & $42.5 / 0.00$ (\texttt{10,20,10}) \\
\textbf{v9.3 S5} & $-59.10 / -61.49 / -69.13$ & $-58.75 \pm 1.01$ & $\mathbf{+23.16 \pm 4.95}$ & $48.1 / \mathbf{5.33}$ (\texttt{20,10,10}) & $\mathbf{-58.37 \pm 0.86}$ & $+18.45 \pm 16.85$ & $41.2 / 0.00$ (\texttt{10,20,10}) \\
\textbf{v9.3 S6} & $-60.49 / -63.60 / -72.29$ & $-61.53 \pm 1.29$ & $\mathbf{+21.30 \pm 4.03}$ & $48.0 / \mathbf{5.34}$ (\texttt{20,10,10}) & $\mathbf{-58.23 \pm 6.11}$ & $+12.42 \pm 14.65$ & $40.4 / 0.00$ (\texttt{10,20,10}) \\
\midrule
\textbf{v9.4 S1} & $-52.53 / -53.39 / -51.81$ & $\mathbf{-49.13 \pm 5.22}$ & $+3.26 \pm 3.52$ & $\mathbf{58.1 / 10.63}$ (\texttt{10,10,10}) & $-49.35 \pm 4.00$ & $\mathbf{+5.68 \pm 2.32}$ & $55.4 / 10.12$ (\texttt{10,10,10}) \\
\textbf{v9.4 S2} & $-52.74 / -53.94 / -64.31$ & $-52.03 \pm 4.97$ & $\mathbf{+27.85 \pm 4.59}$ & $\mathbf{48.6 / 5.33}$ (\texttt{10,10,10}) & $\mathbf{-51.88 \pm 4.01}$ & $+21.86 \pm 20.87$ & $40.0 / 0.24$ (\texttt{10,10,10}) \\
\textbf{v9.4 S3} & $-60.67 / -70.01 / -104.22$ & $-63.53 \pm 2.17$ & $\mathbf{+27.35 \pm 11.16}$ & $\mathbf{49.2 / 5.33}$ (\texttt{10,10,10}) & $\mathbf{-62.20 \pm 0.57}$ & $+12.55 \pm 13.65$ & $40.0 / 1.52$ (\texttt{10,10,10}) \\
\textbf{v9.4 S4} & $-59.01 / -67.62 / -82.18$ & $-60.48 \pm 5.03$ & $+14.83 \pm 14.35$ & $\mathbf{48.8 / 5.33}$ (\texttt{10,10,10}) & $\mathbf{-58.48 \pm 4.70}$ & $\mathbf{+29.57 \pm 24.06}$ & $40.0 / 0.05$ (\texttt{10,20,10}) \\
\textbf{v9.4 S5} & $-58.26 / -62.16 / -68.73$ & $-58.30 \pm 0.51$ & $+11.53 \pm 21.09$ & $\mathbf{48.6 / 5.33}$ (\texttt{10,10,10}) & $\mathbf{-56.84 \pm 4.11}$ & $\mathbf{+16.73 \pm 9.64}$ & $40.0 / 0.21$ (\texttt{20,40,10}) \\
\textbf{v9.4 S6} & $-58.74 / -63.83 / -74.96$ & $\mathbf{-58.48 \pm 1.55}$ & $+9.15 \pm 7.12$ & $\mathbf{49.3 / 5.33}$ (\texttt{10,10,10}) & $-59.45 \pm 1.39$ & $\mathbf{+9.72 \pm 13.89}$ & $40.1 / 0.01$ (\texttt{20,40,10}) \\
\bottomrule
\end{tabular}}
\end{table}

Three findings stand out in \texttt{v9.3}.\par
(1) \emph{Online plasticity and post-birth neurogenesis}: \texttt{dendrite} shows positive mean lifetime synaptic gains across every post-tidepool biome (\texttt{S2} $+29.03 \pm 10.10$, \texttt{S3} $+40.35 \pm 5.90$, \texttt{S4} $+32.06 \pm 3.52$, \texttt{S5} $+23.16 \pm 4.95$, \texttt{S6} $+21.30 \pm 4.03$), outperforming \texttt{no\_dendrite} on $\Delta L_\phi$ across \texttt{S1} and \texttt{S3--S6} (notably $+32.06$ vs.\ $+8.29$ on \texttt{S4}, lifting total \texttt{S4} fitness to $-60.33 \pm 3.77$ vs.\ $-67.85 \pm 1.18$). Moreover, \texttt{dendrite} unlocks sustained post-birth neurogenesis ($\text{mit} = 5.33\text{--}5.34$, driven by seed \texttt{303} recruiting all $16$ dormant slots to reach $\text{awake} = 64.0$), whereas \texttt{no\_dendrite} drops to $\text{mit} = 0.00$ on \texttt{S2/S4/S5/S6} and prunes internal cells toward the boundary ($\text{awake} = 40.4$ on \texttt{S6}).
\par (2) \emph{Observed 3D palm retention}: in zero-retrain 3D MuJoCo \texttt{Hand16-3D} ($n=128$ episodes/seed), all six \texttt{v9.3} champions ($768/768$ episodes) maintain $100.0\%$ in-palm retention, with $3/3$ \texttt{dendrite} seeds showing significant positive online plasticity ($\Delta L_\phi = +6.77, +7.41, +7.05$; $p \le 7.93\times 10^{-4}$).
\par (3) \emph{Width under extensive costs}: despite strong $\Delta L_\phi$, zero-retrain Stage-6 brain widening on \texttt{v9.3 dendrite} exhibits a net decline (\texttt{n48h0} $-59.77 \pm 4.24 \to \text{\texttt{n64h8}} -60.76 \pm 0.60 \to \text{\texttt{n128h8}} -63.85 \pm 5.25 \to \text{\texttt{n256h8}} -63.18 \pm 4.11$; Table~\ref{tab:scaling} \& Figure~\ref{fig:v94_scaling}a), and high-neurogenesis \texttt{dendrite} trails low-awake \texttt{no\_dendrite} on \texttt{S6} ($-61.53$ vs.\ $-58.23$) and \texttt{Quad8-3D} ($+24.01$ vs.\ $+49.85$). At full occupancy in a 64-slot pool, 24 hidden cells and 4,032 directed edges incur costs even at zero firing. This suggests a possible mechanism. Widening with fixed initial activity also changes the number of available dormant slots.

\section{\texorpdfstring{Results III: Event-Driven Synaptic ATP and 3D Transfer (\texttt{StreamDNA v9.4})}{Results III: Event-Driven Synaptic ATP and 3D Transfer (StreamDNA v9.4)}}

\subsection{Unlocking Positive Stage-6 Hidden-Interneuron Scaling}
\begin{figure}[!t]
  \centering
  \includegraphics[width=0.98\linewidth]{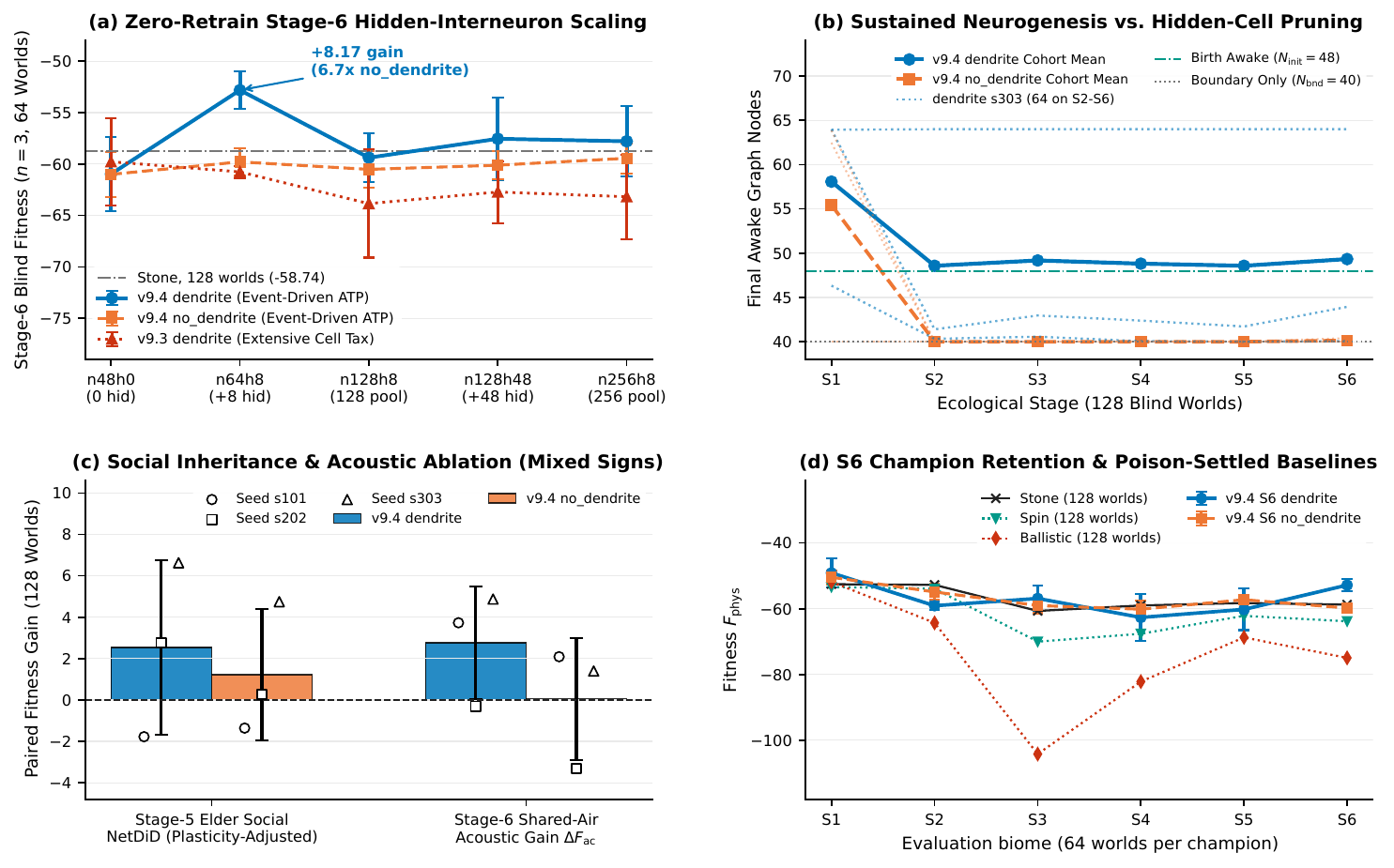}
  \caption{\textbf{\texttt{StreamDNA v9.4} Event-Driven Cortical Energetics, Hidden-Interneuron Scaling, and Mechanistic Audits ($n=3$ unfiltered seeds, $\text{ddof}=1$, IEEE FP64, \texttt{allocs = 0}).} \textbf{(a)} Stage-6 zero-retrain brain-size scaling ($64$-world sweep): \texttt{v9.4} shows a $+8.17$ gain from \texttt{n48h0} to \texttt{n64h8} on \texttt{dendrite} ($6.7\times$ \texttt{no\_dendrite}'s $+1.22$), reversing \texttt{v9.3}'s extensive cell-tax decline. \textbf{(b)} Final awake node counts across \texttt{S1..S6} ($128$ blind worlds), contrasting sustained \texttt{dendrite} neurogenesis (\texttt{s303} at $64.0$ on S2--S6) against \texttt{no\_dendrite} pruning toward the boundary ($40.0\text{--}40.1$). \textbf{(c)} Stage-5 plasticity-adjusted Social \texttt{NetDiD} and Stage-6 focal acoustic-mute gain $\Delta F_{\text{ac}}$ ($128$ paired worlds; individual seeds plotted as markers, showing mixed signs). \textbf{(d)} Zero-shot 6-biome backward retention of Stage-6 champions on 64 worlds with separate 128-world baseline references.}
  \label{fig:v94_scaling}
\end{figure}

Replacing Eq.~\eqref{eq:atp_ext} with Attwell-Laughlin intensive event-driven synaptic ATP (Eq.~\eqref{eq:atp_v94}), $500$-tick slow receptor drift, and local boundary-layer chemoreception in \texttt{StreamDNA v9.4} (\texttt{0fd1345}, $\max|E_{\text{err}}| \le 3.52\times 10^{-12}$ on evolved agents, \texttt{allocs = 0}) coincides with a reversal of \texttt{v9.3}'s Stage-6 scaling inversion (Table~\ref{tab:scaling} and Figure~\ref{fig:v94_scaling}).

\begin{table}[!htbp]
\centering
\caption{\textbf{Zero-Retrain Activity-$\mu$P Brain-Size Scaling on Stage 4 and Stage 6 (\texttt{v9.3} Extensive Cell Tax vs.\ \texttt{v9.4} Event-Driven Synaptic ATP).} Unfiltered $n=3$ outer seeds ($\text{ddof}=1$) evaluated on the paired $64$-world width-scaling prefix ($w_i \in [0, 64)$ in the respective version; \texttt{n}$M$\texttt{h}$K$: pool capacity $N_{\max}=M$, birth awake hidden interneurons $N_{\text{init,hid}}=K$ beyond $N_{\text{bnd}}=40$). Gain is n64h8 minus n48h0.}
\label{tab:scaling}
\resizebox{\linewidth}{!}{%
\begin{tabular}{@{}llcccccc@{}}
\toprule
Version and arm & Stage & n48h0 & n64h8 & n128h8 & n128h48 & n256h8 & Gain \\
\midrule
\texttt{v9.3 dendrite} & S4 & $-58.73 \pm 6.76$ & $-58.75 \pm 4.39$ & $-65.87 \pm 13.54$ & $-62.14 \pm 7.15$ & $-64.32 \pm 11.02$ & $-0.02$ \\
\texttt{v9.3 dendrite} & S6 & $-59.77 \pm 4.24$ & $-60.76 \pm 0.60$ & $-63.85 \pm 5.25$ & $-62.72 \pm 3.01$ & $-63.18 \pm 4.11$ & $-0.99$ \\
\texttt{v9.3 no\_dendrite} & S6 & $-56.11 \pm 6.09$ & $-55.88 \pm 8.55$ & $-55.88 \pm 8.55$ & $-57.25 \pm 4.50$ & $-55.88 \pm 8.55$ & $+0.24$ \\
\texttt{v9.3 no\_dendrite} & S4 & $-70.14 \pm 8.76$ & $-72.24 \pm 3.03$ & $-72.24 \pm 3.03$ & $-68.70 \pm 6.63$ & $-72.24 \pm 3.03$ & $-2.10$ \\
\midrule
\texttt{v9.4 dendrite} & S4 & $-60.70 \pm 0.28$ & $-62.19 \pm 8.55$ & $-62.53 \pm 5.43$ & $-60.76 \pm 4.35$ & $-61.79 \pm 5.74$ & $-1.49$ \\
\textbf{\texttt{v9.4 dendrite}} & \textbf{S6} & $\mathbf{-60.98 \pm 3.62}$ & $\mathbf{-52.81 \pm 1.83}$ & $\mathbf{-59.38 \pm 2.36}$ & $\mathbf{-57.54 \pm 4.02}$ & $\mathbf{-57.79 \pm 3.45}$ & $\mathbf{+8.17}$ \\
\texttt{v9.4 no\_dendrite} & S4 & $-61.24 \pm 6.00$ & $-60.69 \pm 6.23$ & $-61.04 \pm 6.07$ & $-61.04 \pm 6.07$ & $-60.44 \pm 6.37$ & $+0.55$ \\
\textbf{\texttt{v9.4 no\_dendrite}} & \textbf{S6} & $-61.00 \pm 2.18$ & $-59.79 \pm 1.35$ & $-60.52 \pm 1.77$ & $-60.11 \pm 1.40$ & $-59.44 \pm 1.47$ & $\mathbf{+1.22}$ \\
\bottomrule
\end{tabular}}
\end{table}

\paragraph{1. Stage-6 Hidden-Interneuron Interaction with $\delta_i$ and Evaluation-Slice Transparency.}
To prevent any ambiguity across evaluation subsets in \texttt{audit\_v94\_full\_5090.json}, we distinguish the full $128$-world primary stage audit ($w_i \in [0, 128)$, Table~\ref{tab:v93_v94}) from its $64$-world prefix ($w_i \in [0, 64)$, used for the 60-batch width-scaling and 6-stage retention sweeps). On the full $128$-world Stage-6 suite, \texttt{v9.4 dendrite} ($-58.48 \pm 1.55$, $\text{repro} = 0.091$, food/toxin ratio $1.27$) scores nominally above \texttt{no\_dendrite} ($-59.45 \pm 1.39$, $\text{repro} = 0.060$, food/toxin $1.07$, $+0.97$ margin) as well as matched $128$-world \texttt{passive\_stone} ($-58.74$, $+0.26$ margin with $11.7\times$ the reproduction rate of stone at $0.008$), \texttt{true\_spin} ($-63.83$), and \texttt{true\_ballistic} ($-74.96$). Across the paired $64$-world Stage-6 width sweep (Table~\ref{tab:scaling}), \emph{both} arms achieve positive gains over \texttt{n48h0} at every expanded pool (\texttt{n64h8}, \texttt{n128h8}, \texttt{n128h48}, \texttt{n256h8}): \texttt{dendrite} improves by \textbf{$+8.17$ points} on the exact same $64$ worlds from \texttt{n48h0} ($-60.98 \pm 3.62$) to \texttt{n64h8} ($-52.81 \pm 1.83$), representing a gain $6.7$ times that of \texttt{no\_dendrite} ($+1.22$, $-61.00 \to -59.79$), and a $+6.98$ world-matched lead over \texttt{no\_dendrite n64h8} ($-59.79$). Even at $+48$ birth hidden interneurons (\texttt{n128h48}: $-57.54 \pm 4.02$) or a $256$-node pool (\texttt{n256h8}: $-57.79 \pm 3.45$), \texttt{v9.4 dendrite} stays $+3.19\text{ to }+3.44$ points above \texttt{n48h0}.

\paragraph{Numerical sensitivity.}
The archived figures above are receipt values. Recompiling the unchanged CPU bridge with GCC 13.3 and glibc 2.39 gave $-59.37\pm4.72$ and $-53.65\pm3.11$ for the same two S6 dendrite geometries. Paired seed changes were $-1.14,+4.42,+13.87$ (mean $+5.72$, SD $7.59$), versus a mean $+1.22$ without the messenger. For the v9.3 control arm a small S6 gain of $+0.24$ changed sign ($-0.28$). The direction of the v9.4 dendrite mean replicated, but the magnitude is sensitive to execution environment. The receipts do not pin the original math libraries, so the precise cause remains unresolved. On the full 128 worlds this replay scored $-58.69\pm1.33$ versus stone at $-58.74$. The local 64-world stone score was $-56.66$. The contrast changes both pool capacity and initial hidden count in every agent. The larger pools do not follow a monotone scaling law.

Two additional contrasts help interpret the result.\par
(i) \emph{Dendritic information flow vs.\ genome parameter duplication}: under the strict paired $128$-world duplication gate, all three \texttt{v9.4 dendrite} lineages declined all triggered $H \to 2H$ expansions and remained at \textbf{$1{,}120\text{ B}$ ($H=10$)} across \texttt{S1..S6} while sustaining internal interneurons ($\text{awake} = 48.6\text{--}58.1$; \texttt{s303} on S2--S6 recruiting all $16$ dormant slots to $\text{awake} = 64.0, \text{mit} = 16.0$), whereas \texttt{no\_dendrite} accepted duplications up to $2{,}240\text{--}4{,}480\text{ B}$ ($H \in \{20, 40\}$ on \texttt{s101/s202}) yet pruned internal cells via apoptosis back to the $40$-wire boundary ($\text{awake} = 40.0\text{--}40.1$ on \texttt{S2--S6}). The endpoints differ in evolved parameters and capacity. This comparison cannot establish that a wider genome could never compensate for the missing channel.
\par (ii) \emph{Cost of movement}. On S3--S6 the stone control pays basal and idle brain cost but avoids active movement. Its mean ranges from $-60.67$ to $-58.26$, with at most $0.008$ reproductions per life. With delayed $-38$ toxins and predators, disabling edge updates in the dendrite lineages gives means from $-90.88$ to $-67.63$. The primary ablation disables updates in all agents, whereas the social controls disable focal updates separately. The stone baseline uses zero-genome peers. Stage-4 dendrite fitness falls by $1.49$ points in the width contrast.

\paragraph{2. Stage-5 Social DiD, Stage-6 Acoustic Ablation, and Backward Retention (Figure~\ref{fig:v94_scaling}c--d).}
In the $128$-world Stage-5 plasticity-adjusted social Difference-in-Differences audit, $\text{NetDiD} = (F_{\text{exp}}^{\text{plast}} - F_{\text{naive}}^{\text{plast}}) - (F_{\text{exp}}^{\text{noplast}} - F_{\text{naive}}^{\text{noplast}})$, \texttt{v9.4 dendrite} reaches $+2.54 \pm 4.21$ (\texttt{s101} $-1.77$, \texttt{s202} $+2.76$, \texttt{s303} $+6.63$) versus $+1.22 \pm 3.16$ for \texttt{no\_dendrite} (\texttt{s101} $-1.36$, \texttt{s202} $+0.27$, \texttt{s303} $+4.75$). In Stage-6 focal ear-muting ($\Delta F_{\text{ac}} = F_{\text{normal}} - F_{\text{muted}}$ across $128$ paired worlds), \texttt{v9.4 dendrite} shifts from \texttt{v9.3}'s $-1.16 \pm 1.46$ to $+2.76 \pm 2.73$ (\texttt{s101} $+3.73$, \texttt{s202} $-0.31$, \texttt{s303} $+4.87$) versus $+0.06 \pm 2.94$ on \texttt{no\_dendrite} (\texttt{s101} $+2.09$, \texttt{s202} $-3.32$, \texttt{s303} $+1.40$). Because the three seeds have mixed signs on each metric, we treat both strictly as descriptive differences ($2/3$ seeds positive) rather than confirmed population-level effects. Across zero-shot backward retention on \texttt{S1..S6} ($64$ worlds/stage; Figure~\ref{fig:v94_scaling}d), final Stage-6 \texttt{dendrite} champions score $[-49.10, -59.08, -56.88, -62.65, -60.21, -52.81]$ and \texttt{no\_dendrite} champions score $[-50.43, -54.90, -59.03, -60.15, -57.26, -59.79]$.

\subsection{\texorpdfstring{Zero-Retrain 3D MuJoCo Cross-Universe Transfer Exam ($n=128$ Paired FP64 Episodes)}{Zero-Retrain 3D MuJoCo Cross-Universe Transfer Exam (n=128 Paired FP64 Episodes)}}
\begin{figure}[!htbp]
  \centering
  \includegraphics[width=0.99\linewidth]{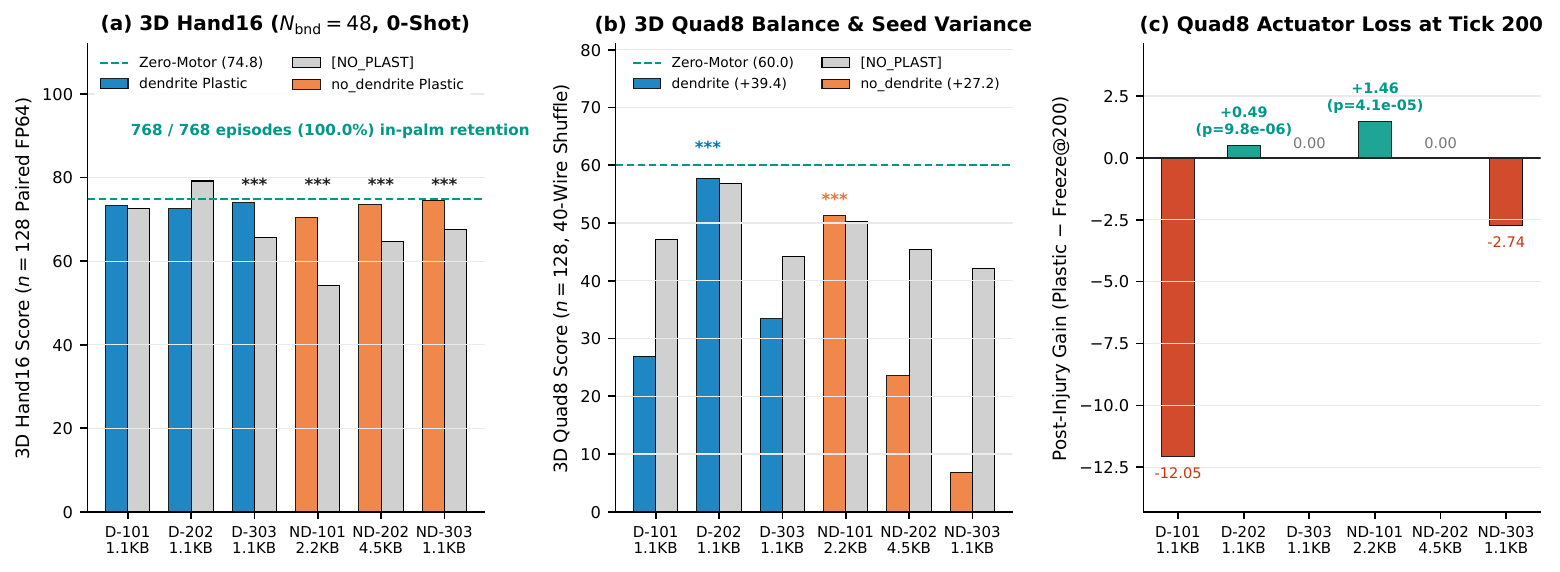}
  \caption{\textbf{\texttt{StreamDNA v9.4} Zero-Retrain 3D MuJoCo Cross-Universe Transfer ($n_{\text{inner}}=128$ paired CPU FP64 episodes/champion, \texttt{allocs = 0}, mandatory birth wire shuffle).} \textbf{(a)} Unseen 16-DoF \texttt{Hand16-3D} ($N_{\text{bnd}}=48 \neq 40$): $768/768$ ($100.0\%$) palm retention matching zero motor, with separate score contrasts ($***$: Wilcoxon $p < 10^{-8}$). \textbf{(b)} Unseen 8-DoF \texttt{Quad8-3D} ($N_{\text{bnd}}=40$, positive score contrasts marked $***$ at $p<10^{-3}$): \texttt{dendrite} mean ($+39.38$) exceeds \texttt{no\_dendrite} ($+27.23$) while exposing blind-shuffle seed variance below static standing ($+60.00$). \textbf{(c)} Tick-200 actuator-loss contrast ($\text{sevDiD} = F_{\text{post}}^{\text{plast}} - F_{\text{post}}^{\text{freeze@200}}$), showing positive post-injury differences on \texttt{dendrite s202} ($p=9.8\times 10^{-6}$) and \texttt{no\_dendrite s101} ($p=4.1\times 10^{-5}$).}
  \label{fig:v94_3d}
\end{figure}

Finally, we evaluated all six frozen 2D-evolved \texttt{v9.4} Stage-6 champions zero-shot in unseen 3D MuJoCo physics (\texttt{eval\_v94\_cross\_universe.py}: CPU IEEE FP64, $n_{\text{inner}}=128$ paired episodes/champion, Receptor AGC $v_k(0)=1.0$, full birth-time wire shuffle \texttt{perm\_all}, \texttt{total\_runtime\_allocs = 0}; Table~\ref{tab:v94_3d} and Figure~\ref{fig:v94_3d}):

These tests supply task-specific feedback. Each score sums the increments $d_t$ sent to the next tick via the bloodstream. In-palm ticks require horizontal radius below 0.085 and height above 0.015. Retention averages their fraction over 300 planned ticks. Hand increments combine a palm term ($+0.25$ inside, $-0.35$ outside), $0.50\tanh(\omega_z)$, effort cost and a drop penalty. Quadruped increments combine clipped forward velocity, upright orientation, effort and fall penalties. The reserve clips $E+d_t-b$ to $[5,110]$, with $b=0.03$ for the hand and $0.04$ for the quadruped. Brain ATP is returned but is not deducted in these 3D scores. The injury sets two actuator force limits on one leg to zero at tick 200 without removing limb mass. The reported post gain (\texttt{severance\_post\_did}) is a paired post-injury score difference against freezing edge updates at 200. There is no uninjured control for this difference. Episodes ending before the intervention contribute zero to both post scores. In seed order, $119,128,100$ dendrite and $113,89,71$ control episodes reached the intervention.

\begin{table}[!htbp]
\centering
\caption{\textbf{\texttt{StreamDNA v9.4} Zero-Retrain 3D MuJoCo Cross-Universe Transfer Exam} (Frozen 2D-Evolved Stage-6 Champions $\to$ Unseen 3D \texttt{Quad8-3D} [$N_{\text{bnd}}=40$, tick-200 leg actuator loss] and \texttt{Hand16-3D} [$N_{\text{bnd}}=48$], CPU IEEE FP64, $n_{\text{inner}}=128$ paired episodes/champion, \texttt{runtime\_allocs = 0}, two-sided within-champion Wilcoxon signed-rank $p$).}
\label{tab:v94_3d}
\resizebox{\linewidth}{!}{%
\begin{tabular}{@{}llccccc@{}}
\toprule
& & \multicolumn{3}{c}{Quad8-3D} & \multicolumn{2}{c}{Hand16-3D}\\ \cmidrule(lr){3-5}\cmidrule(lr){6-7}
Arm / seed & DNA & Score ($\Delta L_\phi$, $p$) & Fwd / Up & Post gain ($p$) & Score ($\Delta L_\phi$, $p$) & Palm / $|\boldsymbol{\omega}|$ \\
\midrule
\texttt{Zero-Motor} & --- & $+60.00$ & $0.000\text{ m} / 1.000$ & --- & $+74.80$ & $100.0\% / 0.030$ \\
\midrule
\texttt{dendrite s101} & $1{,}120\text{ B}$ & $+26.97$ ($-20.19$, $1.9\times 10^{-2}$) & $+0.017\text{ m} / 0.911$ & $-12.05$ ($1.8\times 10^{-2}$) & $+73.31$ ($+0.61$, $0.152$) & $\mathbf{100.0\%} / 1.253$ \\
\textbf{\texttt{dendrite s202}} & $1{,}120\text{ B}$ & $\mathbf{+57.74}$ ($\mathbf{+0.90}$, $\mathbf{2.1\times 10^{-4}}$) & $+0.072\text{ m} / \mathbf{0.982}$ & $\mathbf{+0.49}$ ($\mathbf{9.8\times 10^{-6}}$) & $+72.51$ ($-6.68$, $1.6\times 10^{-2}$) & $\mathbf{100.0\%} / 0.352$ \\
\textbf{\texttt{dendrite s303}} & $1{,}120\text{ B}$ & $+33.42$ ($-10.82$, $0.206$) & $-0.085\text{ m} / 0.837$ & $+0.00$ ($1.00$) & $\mathbf{+73.99}$ ($\mathbf{+8.22}$, $\mathbf{1.2\times 10^{-22}}$) & $\mathbf{100.0\%} / 0.413$ \\
\textbf{\texttt{dendrite} ($n=3$)} & $1{,}120\text{ B}$ & $\mathbf{+39.38 \pm 16.23}$ ($-10.04$) & $+0.001\text{ m} / \mathbf{0.910}$ & $-3.85 \pm 7.10$ & $\mathbf{+73.27 \pm 0.74}$ ($+0.72$) & $\mathbf{100.0\%} / 0.672$ \\
\midrule
\textbf{\texttt{no\_dend s101}} & $2{,}240\text{ B}$ & $\mathbf{+51.24}$ ($\mathbf{+0.98}$, $\mathbf{1.5\times 10^{-6}}$) & $\mathbf{+0.143\text{ m}} / 0.903$ & $\mathbf{+1.46}$ ($\mathbf{4.1\times 10^{-5}}$) & $+70.46$ ($\mathbf{+16.28}$, $\mathbf{2.7\times 10^{-9}}$) & $\mathbf{100.0\%} / 0.933$ \\
\texttt{no\_dend s202} & $4{,}480\text{ B}$ & $+23.57$ ($-21.78$, $0.190$) & $-0.109\text{ m} / 0.752$ & $+0.00$ ($1.00$) & $+73.54$ ($\mathbf{+8.90}$, $\mathbf{1.1\times 10^{-22}}$) & $\mathbf{100.0\%} / 0.242$ \\
\texttt{no\_dend s303} & $1{,}120\text{ B}$ & $+6.88$ ($-35.33$, $5.0\times 10^{-7}$) & $-0.120\text{ m} / 0.736$ & $-2.74$ ($2.6\times 10^{-2}$) & $\mathbf{+74.63}$ ($\mathbf{+7.08}$, $\mathbf{1.1\times 10^{-19}}$) & $\mathbf{100.0\%} / 0.983$ \\
\textbf{\texttt{no\_dend} ($n=3$)} & $1.1\text{--}4.5\text{ KB}$ & $+27.23 \pm 22.41$ ($-18.71$) & $-0.029\text{ m} / 0.797$ & $-0.43 \pm 2.13$ & $+72.88 \pm 2.16$ ($\mathbf{+10.75}$) & $\mathbf{100.0\%} / 0.719$ \\
\bottomrule
\end{tabular}}
\end{table}

\begin{enumerate}
  \item \textbf{Unseen 16-DoF Dexterous Hand (\texttt{Hand16-3D}, $N_{\text{bnd}}=48 \neq 40$)}: Expanding boundary ports from $40$ to $48$ yields \textbf{$768/768$ episodes ($100.0\%$) of in-palm sphere retention} across all six \texttt{v9.4} champions (matching \texttt{v9.3}'s $768/768$, while sustaining sphere angular speed $|\boldsymbol{\omega}| = 0.672\text{--}0.719\text{ rad/s}$ vs.\ static \texttt{Zero-Motor} $0.030$). \texttt{dendrite} achieves a tighter, slightly higher total score ($+73.27 \pm 0.74$ vs.\ \texttt{no\_dendrite} $+72.88 \pm 2.16$), with \texttt{dendrite s303} ($\Delta L_\phi = +8.22$, $p = 1.18\times 10^{-22}$) and all $3/3$ \texttt{no\_dendrite} seeds (\texttt{s101} $+16.28$, $p=2.72\times 10^{-9}$; \texttt{s202} $+8.90$, $p=1.07\times 10^{-22}$; \texttt{s303} $+7.08$, $p=1.11\times 10^{-19}$) demonstrating positive score differences over frozen \texttt{[NO\_PLAST]} birth weights (while \texttt{dendrite s202}'s frozen controller scores $+79.20$, yielding $\Delta L_\phi = -6.68$).
  \item \textbf{Unseen 8-DoF Quadruped and Tick-200 Actuator Loss (\texttt{Quad8-3D}, $N_{\text{bnd}}=40$)}: The cross-version comparison moves \texttt{dendrite}'s 3D quadruped score from $+24.01 \pm 24.26$ (\texttt{v9.3}) to \textbf{$+39.38 \pm 16.23$} (\texttt{v9.4}, upright $0.910$), surpassing \texttt{no\_dendrite} ($+27.23 \pm 22.41$, upright $0.797$). Freezing $L_\phi$ specifically at simulated impairment ($t=200$, \texttt{noheal\_200}) versus keeping $L_\phi$ active shows positive within-champion score differences on two champions (score SDs here are across episodes): \textbf{\texttt{dendrite s202}} (score $+57.74 \pm 3.50$, upright $0.982$, $\Delta L_\phi = +0.90$ [$p = 2.13\times 10^{-4}$], post-injury $\text{sevDiD} = +0.49$ [$p = 9.81\times 10^{-6}$]) and \textbf{\texttt{no\_dendrite s101}} (score $+51.24 \pm 27.36$, forward $+0.143\text{ m}$, $\Delta L_\phi = +0.98$ [$p = 1.48\times 10^{-6}$], $\text{sevDiD} = +1.46$ [$p = 4.14\times 10^{-5}$]). Two post-injury contrasts are negative and two zero. Conversely, under random 40-wire birth shuffling without any 3D morphology prior, other seeds (\texttt{dendrite s101/s303}, \texttt{no\_dendrite s202/s303}) exhibit negative $\Delta L_\phi$ and pull cohort means below static \texttt{Zero-Motor} standing ($+60.00$).
\end{enumerate}

\section{Limitations and Open Frontiers}
Four quantitative boundaries remain unsolved in \texttt{StreamDNA v9.4} and define direct targets for future work:
\begin{enumerate}
  \item \textbf{Tool use and cooperation.} At reported population 96, every v9.4 checkpoint tested on S4 and S6 recorded zero deep-crevice extractions in 128 worlds. S6 also yielded zero heavy-shell fractures in 128 worlds per champion. These are world counters, not evidence of individual intent. The crevice item carries 65 energy units and heavy prey 80. Ordinary shell fracture totals ranged from 3 to 16 events per batch and mean grasp durations from 0.008 to 3.56 ticks per life.
  \item \textbf{Width and social effects.} The S4 dendrite width contrast remains negative. With three outer seeds, social and auditory effects vary in sign. The acoustic mean of $+2.76$ with SD $2.73$ illustrates why sample SD should not be read as a confidence interval.
  \item \textbf{Blind 40-wire transfer.} All six quadruped means fall below static standing ($+60.00$) over the 400-tick horizon. Both arms have negative mean post-injury contrasts. The two positive cases do not establish general locomotion or recovery.
  \item \textbf{Multi-cue interference.} In v8.0, performance ranges from $24.4\%$ to $31.7\%$ across the separate four-action tests with 14 or 35 intervening distractors. These results do not identify the mechanism of interference.
\end{enumerate}

\section*{Reproducibility, Data Availability, and Disclosures}
\paragraph{Data and Code Availability.}
The \href{https://github.com/EdwardOptimization/streamdna}{StreamDNA repository} includes the C++ interpreters, CUDA kernels, tests, binary genomes and JSON receipts (commits \texttt{192f206} for v9.3 and \texttt{0fd1345} for v9.4). The figure script reads the archived values. The CPU script \texttt{paper/replay\_width.py} independently evaluates the 64-world contrasts. The 3D v9.4 CPU replay matched the archived metrics including all 18 paired test values.

\paragraph{Author Contributions, Funding, Ethics, and AI Tool Disclosure.}
Yaonan Qu conceived the research program, designed the mathematical architectures, anti-crutch gates, and ecological protocols, and executed the experiments. This independent research received no external grant funding, and the author declares no competing financial interests. No human subjects, animal subjects, or personally identifiable data were involved. Large language model coding and editorial assistants were used under human supervision for C++/CUDA/Python test harness implementation, automated mutation-trap auditing, figure layout scripting, and manuscript prose editing.

\raggedright
\renewcommand{\bibfont}{\small}

\end{document}